\documentclass[11pt]{article}

\usepackage[preprint]{acl}
\usepackage{times}
\usepackage{latexsym}
\usepackage[T1]{fontenc}
\usepackage[utf8]{inputenc}
\usepackage{microtype}
\usepackage{inconsolata}
\usepackage{graphicx}
\usepackage{amsmath,amssymb}
\usepackage{booktabs}
\usepackage{xcolor}
\usepackage{colortbl}
\colorlet{red}{black}
\DeclareMathSizes{7.6}{7.6}{6}{5}
\usepackage{cuted}

\newcommand{\norm}[1]{\left\lVert #1\right\rVert}

\usepackage{etoolbox}
\makeatletter
\ifacl@anonymize\else
  \newcommand*{\OPDbrand}{%
    \vskip -0.8em
    \hbox to \textwidth{\includegraphics[width=.31\textwidth]{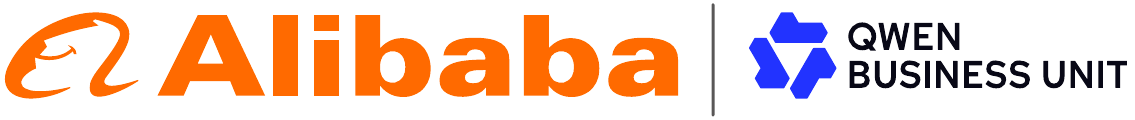}\hfil}%
    \vskip .15em
  }
  \AtBeginDocument{%
    \patchcmd{\@maketitle}{\linewidth\hsize}{\linewidth\hsize\OPDbrand}%
      {}{\PackageError{opd}{Cannot insert the preprint logo}{Check the ACL title block.}}%
  }
\fi
\makeatother

\title{Why Do So Few Tokens Suffice for On-Policy Distillation?\\
A Gradient-Based Analysis}
\author{%
  Yifan He \quad Rui Su \quad Feng Lv \quad Yang Yang \quad Guanjun Jiang \\
  Qwen Business Unit of Alibaba \\
  {\small\texttt{\{hyf539439, surui.su, lvfeng.lv, chris.yang, guanj.jianggj\}@alibaba-inc.com}}%
}

\begin{document}
\maketitle
\begingroup
\setlength{\stripsep}{0pt}
\begin{strip}
\centering
\captionsetup{hypcap=false}
\includegraphics[width=\textwidth]{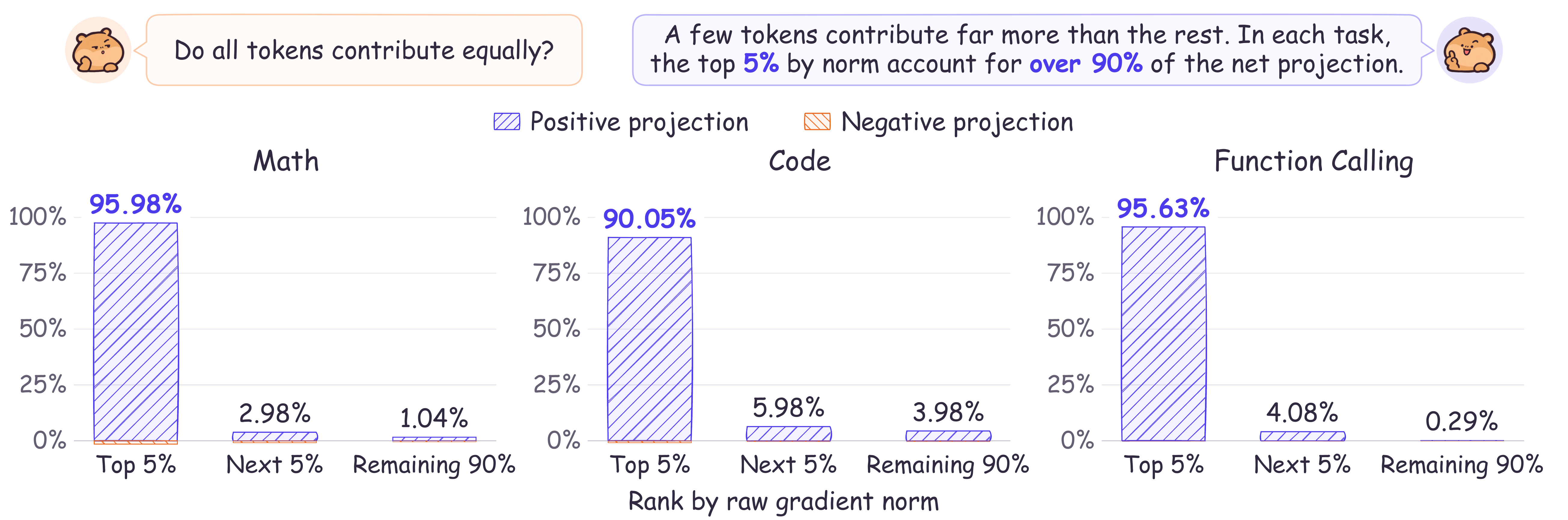}
\begingroup
\hypersetup{linkcolor=red}
\captionof{figure}{\textbf{Token contributions are highly concentrated.} We rank tokens by gradient norm within each response. Bars show positive and negative projections onto the full response gradient. The percentage above each bar gives the group's net projection, averaged over 500 responses per task before distillation.}
\label{fig:concentration}
\endgroup

\par\vspace{12pt}
\end{strip}
\endgroup

\begin{abstract}
On-policy distillation (OPD) provides feedback on every student-generated token, yet recent work shows that a small fraction can suffice.
Why does sparse supervision work?
Using distinct teacher--student pairs for mathematical reasoning, code generation, and function calling, we find that dense supervision yields a surprisingly concentrated learning signal.
On average, the top 5\% of tokens by gradient norm account for over 90\% of the net projection, which holds across tasks and training stages.
To efficiently identify these tokens, we introduce NormProxy, a lightweight scoring method that requires no per-token backpropagation.
With just 1\% of tokens per batch, NormProxy rivals full OPD's final performance across all three tasks.
Although existing methods score tokens differently, effective selection strategies also tend to favor high-norm tokens and better preserve the full OPD gradient direction, suggesting a shared underlying mechanism.
To understand what drives these gains, we decompose each method's AdamW update into components parallel and orthogonal to the full OPD update.
Across six selection rules and three tasks, training with the parallel component alone preserves most or all gains, whereas the orthogonal component alone is ineffective or even harmful.
Finally, our analysis reveals that high-norm tokens often mark decisions that steer and structure a response.

\end{abstract}

\section{Introduction}
\label{sec:introduction}

\begingroup
\hypersetup{citecolor=red,linkcolor=red}
On-policy distillation (OPD) is now widely used to post-train large language models \citep{armandpour2026unmasking,yu2026dense}.
It allows students to explore their own solutions and refine their reasoning through teacher feedback on every token they generate \citep{agarwal2024onpolicy,lu2025onpolicydistillation}.

Yet recent work on token selection in OPD raises a puzzle.
Supervising a small fraction of tokens can preserve most of the gains from full OPD \citep{wang2026teachability,sheng2026ier}.
\citet{liu2026extreme}, for example, find that supervising just one token per trajectory can still improve reasoning performance.
Existing methods, however, use markedly different criteria to determine which tokens are most valuable for learning.
Some score tokens using student entropy \citep{xu2026tip,jiang2026smopd} or teacher--student disagreement \citep{zhao2026dial,lin2026klfree}, while others focus on the reliability of gradient estimates \citep{sheng2026ier}.

\emph{Why do such different selection rules work with so few tokens?}
Similar outcomes can mask distinct optimization paths.
These rules may favor tokens whose combined gradient aligns with the full OPD gradient.
Alternatively, sparse supervision may steer the student in a different but equally effective direction.

To understand what sparse supervision preserves, we first turn to full OPD.
With teacher feedback on every token, is the learning signal spread throughout the response or concentrated at just a few positions?
A token's contribution depends on both gradient magnitude and direction.
Large gradients can cancel out, while small ones can add up when aligned.
We therefore measure the signed projection of each token's parameter gradient onto the full response gradient.

We apply this analysis to mathematical reasoning, code generation, and function calling, using a different teacher--student pair for each task.
Surprisingly, despite dense supervision, most of the learning signal is concentrated in a small fraction of tokens with large gradient norms (Figure~\ref{fig:concentration}).
This finding motivates us to investigate how much of the benefit of full OPD can be retained by supervising these key tokens alone.
To identify them efficiently during training, we introduce \textbf{\mbox{NormProxy}}, a lightweight proxy for per-token gradient norms.
Even when NormProxy selects just 1\% of tokens per batch for supervision, students rival full OPD's final performance across all three tasks.
\endgroup

\begingroup
This concentration may also explain why such different selection rules work.
We first examine the extent to which these methods favor the tokens identified by NormProxy.
Beyond token overlap, we decompose AdamW updates relative to the full OPD direction to investigate what drives each method's gains.
Finally, we turn to the responses themselves to ask what sets these key tokens apart and what semantic roles they play.
Our main contributions are as follows.

\smallskip
\noindent\textbf{OPD's learning signal is highly concentrated despite dense supervision.}
Across three tasks with distinct teacher--student pairs, gradient contributions remain concentrated in a small fraction of high-norm tokens throughout training.
We introduce NormProxy, a low-cost scoring rule that reliably identifies these tokens at each stage, enabling students to rival full OPD even at very low supervision budgets.

\smallskip
\noindent\textbf{Different token selection methods share a common source of training gains.}
Methods that outperform uniform sampling often show above-chance overlap with NormProxy, suggesting they favor tokens that collectively preserve the full gradient direction.
Across three tasks, projecting each method's AdamW updates onto the full OPD update direction retains most or all of its training gains.
The orthogonal component alone is ineffective or even harmful.

\smallskip
\noindent\textbf{Key tokens often mark decisions that steer and structure a response.}
They tend to occur early in a response and at positions of high student entropy.
Across training stages, these tokens are disproportionately frequent in mathematical strategy selection and revision, code planning, and tool-call delimiters.
\par
\endgroup

\begin{figure*}[t]
  \centering
  \includegraphics[width=\textwidth]{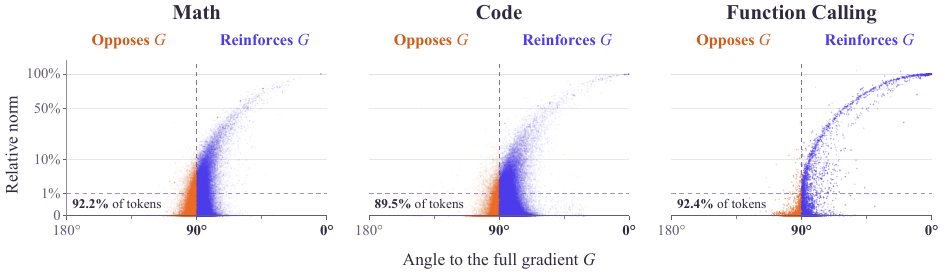}
  \caption{\textbf{Most token gradients are small. Larger ones align better with $G$.} The vertical axis shows relative gradient norm $\norm{g_t}/\norm{G}$ on a power scale (exponent $0.4$). Labels give the share of tokens below the 1\% line, averaged over 500 responses per task at initialization.}
  \label{fig:token-gradient-angle}
\end{figure*}

\section{Related Work}
\label{sec:related}

\subsection{On-Policy Distillation}
\begingroup
\hypersetup{citecolor=red,linkcolor=red}
A student trained to imitate teacher-generated sequences \citep{kim2016sequence} may encounter unfamiliar prefixes at inference time.
Drawing on interactive imitation learning \citep{ross2011dagger}, on-policy distillation (OPD) mitigates this distribution shift by eliciting teacher feedback on student-generated prefixes \citep{lin2020imitkd,agarwal2024onpolicy}.
One approach directly minimizes the divergence between the two models' next-token distributions \citep{agarwal2024onpolicy,jin2026entropyaware,strauss2026which}.
The other uses the teacher--student log-probability gap for each sampled token as the advantage in a policy gradient update \citep{lu2025onpolicydistillation}.
Both approaches support selective token-level supervision.
We focus on the latter.
\par
\endgroup

\subsection{Token Selection in OPD}
\begingroup
\hypersetup{citecolor=red,linkcolor=red}
Supervision in OPD can target reasoning prefixes \citep{zhang2026prefix,liang2026adwin}, individual reasoning steps \citep{chen2026cdopd}, or even one or two tokens per trajectory \citep{liu2026extreme}.
At the token level, teacher--student disagreement is a common selection criterion \citep{jiang2026saopd,sadagopan2026tokenutility}.
DIAL-OPD downweights large log-probability gaps when both models assign low probability to the sampled token \citep{zhao2026dial}.
TIP combines reverse KL divergence with student entropy to capture both uncertainty and confident disagreement \citep{xu2026tip}.
Since disagreements vary in learnability, Teachability-Aware OPD (TA-OPD) weights them by the probability mass the teacher assigns to the student's top candidates \citep{wang2026teachability}.
The information-efficiency ratio (IER) further considers how reliably a single sampled token estimates the gradient at a given prefix \citep{sheng2026ier}.
Despite their different selection criteria, these methods have all shown strong performance under sparse supervision.
Whether their training gains stem from a common mechanism remains unclear.
\par
\endgroup

\begingroup
\hypersetup{citecolor=red,linkcolor=red}
\section{Which Tokens Contribute Most?}
\label{sec:setup}

OPD provides feedback on every generated token. To see how much each contributes to the full response gradient, we examine both the norm and direction of its gradient.

\subsection{Measuring Token Contributions}

\paragraph{Token gradients.}
At prefix $s_t$, the student samples token $y_t$. Let $p_S(t)$ and $p_T(t)$ denote the probabilities that the student and teacher assign to $y_t$ at this prefix. Following \citet{lu2025onpolicydistillation}, we define the token advantage at the sampling policy as
\begin{equation}
 A_t=\operatorname{stopgrad}\!\left(\log p_T(t)-\log p_S(t)\right).
 \label{eq:advantage}
\end{equation}
For a response with $N$ valid tokens, the loss term for token $t$, its parameter gradient, and the full response gradient are
\begin{equation}
 \begin{aligned}
 \ell_t&=-\frac{A_t}{N}\log p_{S,\theta}(y_t\mid s_t),\\
 g_t&=\nabla_\theta\ell_t,\qquad G=\sum_{t=1}^{N}g_t .
 \end{aligned}
 \label{eq:gradient}
\end{equation}

\paragraph{Signed projection.}
Gradients at different positions can reinforce or cancel one another through shared parameters \citep{zhang2026dynamics,yao2026horizons}. Norm alone cannot capture this interaction. For $G\ne 0$, we define the normalized signed contribution of token $t$ along $G$ as
\begin{equation}
 c_t=\frac{\langle g_t,G\rangle}{\norm{G}^2}
     =\frac{\norm{g_t}}{\norm{G}}\cos\theta_t .
 \label{eq:projection}
\end{equation}
The second equality holds for $g_t\ne 0$, where $\theta_t$ is the angle between $g_t$ and $G$.

The contributions sum to one. Positive contributions reinforce $G$, while negative ones partly offset it. For any token subset $S$, its net projection is
\begin{equation}
 C(S)=\sum_{t\in S}c_t
 =\frac{\langle\sum_{t\in S}g_t,G\rangle}{\norm{G}^2}.
 \label{eq:net-projection}
\end{equation}
This quantity can exceed one if the omitted tokens have a negative net contribution.
\par
\endgroup

\begingroup
\hypersetup{citecolor=red,linkcolor=red}
\subsection{High-Norm Tokens Contribute Most}
\label{sec:concentration}

Intuitively, larger gradients should have more influence on the direction of the full gradient $G$. Yet two large gradients with similar norms can nearly cancel if they point in opposite directions. Conversely, many small gradients pointing in similar directions can add up to dominate $G$. How are gradient norms and directions jointly distributed in OPD?

We sample 500 responses per task from the initial student and compute per-token parameter gradients. We report the mean of each statistic across responses, giving each response equal weight.

Figure~\ref{fig:token-gradient-angle} shows that in all three tasks, about 90\% of tokens have gradient norms below 1\% of $\norm{G}$. Angles with $G$ cluster near $90^\circ$ for small gradients and shift toward acute angles as norms increase. To quantify this shift, we rank tokens by gradient norm within each response. Across tasks, the fraction of acute angles ($\theta_t<90^\circ$) ranges from 86.0\% to 97.2\% for the top 5\% of tokens and from 61.3\% to 78.6\% for the rest. We then sum each group's signed contributions to account for cancellation (Equation~\ref{eq:net-projection}). On average, the top 5\% contribute over 90\% of the net projection in each task (Figure~\ref{fig:concentration}). Both patterns persist later in training (Appendix~\ref{app:stages}, Figures~\ref{fig:stage-bins} and~\ref{fig:stage-token-gradient-angle}).

This means that a few high-norm tokens in a response dominate the net projection onto $G$. Computing per-token gradients to identify these key tokens, however, is costly. Can we identify them before backpropagation?
\par
\endgroup

\begingroup
\section{Selecting Tokens with NormProxy}
\label{sec:sparse-opd}
\endgroup

\begin{table*}[!t]
\centering
\begingroup
\definecolor{mbFirst}{HTML}{BFBAF3}
\definecolor{mbSecond}{HTML}{DFDCF9}
\definecolor{mbThird}{HTML}{F1F0FC}
\newcommand{\mbFirstScore}[1]{\cellcolor{mbFirst}\textbf{#1}}
\newcommand{\mbSecondScore}[1]{\cellcolor{mbSecond}#1}
\newcommand{\mbThirdScore}[1]{\cellcolor{mbThird}#1}
\newcommand{\mbPair}[1]{\multicolumn{2}{c}{\makebox[0pt]{\fontsize{6.5}{8}\selectfont\textbf{#1}}}}
\newcommand{\mbBudget}[1]{\raisebox{-2.55\normalbaselineskip}[0pt][0pt]{\textbf{#1}}}
\newlength{\mbStatWidth}
\newcommand{\mbStatWord}[2]{\settowidth{\mbStatWidth}{#1}\makebox[\mbStatWidth][c]{\fontsize{7}{8}\selectfont #2}}
\newcommand{\mbStat}{\mbStatWord{00.00}{Final} & \mbStatWord{Mean}{Mean}}
\fontsize{7.6}{8.5668}\selectfont
\setlength{\tabcolsep}{0.95pt}
\setlength{\aboverulesep}{1.0pt}
\setlength{\belowrulesep}{1.2pt}
\renewcommand{\arraystretch}{1.02}
\begin{tabular*}{\linewidth}{@{\extracolsep{\fill}}cl *{3}{*{3}{r>{\color[gray]{.25}}r}}@{}}
\toprule
& & \multicolumn{6}{c}{\textbf{Math}} & \multicolumn{6}{c}{\textbf{Code}} & \multicolumn{6}{c}{\textbf{Function Calling}} \\
\cmidrule(lr){3-8}\cmidrule(lr){9-14}\cmidrule(lr){15-20}
\textbf{Budget} & \textbf{Method} & \mbPair{MATH500} & \mbPair{AIME\,\&\,HMMT} & \mbPair{Macro} & \mbPair{HE+} & \mbPair{LCB v6} & \mbPair{Macro} & \mbPair{Non-Live} & \mbPair{Live} & \mbPair{Macro} \\
& & \mbStat & \mbStat & \mbStat & \mbStat & \mbStat & \mbStat & \mbStat & \mbStat & \mbStat \\
\midrule
\textemdash{} & Teacher & 94.80 & \mbStatWord{Mean}{\textcolor[gray]{.52}{\textendash{}}} & 45.56 & \mbStatWord{Mean}{\textcolor[gray]{.52}{\textendash{}}} & 70.18 & \mbStatWord{Mean}{\textcolor[gray]{.52}{\textendash{}}} & 79.88 & \mbStatWord{Mean}{\textcolor[gray]{.52}{\textendash{}}} & 52.51 & \mbStatWord{Mean}{\textcolor[gray]{.52}{\textendash{}}} & 66.19 & \mbStatWord{Mean}{\textcolor[gray]{.52}{\textendash{}}} & 83.60 & \mbStatWord{Mean}{\textcolor[gray]{.52}{\textendash{}}} & 70.02 & \mbStatWord{Mean}{\textcolor[gray]{.52}{\textendash{}}} & 76.81 & \mbStatWord{Mean}{\textcolor[gray]{.52}{\textendash{}}} \\
\textemdash{} & Student & 73.00 & \mbStatWord{Mean}{\textcolor[gray]{.52}{\textendash{}}} & 8.89 & \mbStatWord{Mean}{\textcolor[gray]{.52}{\textendash{}}} & 40.94 & \mbStatWord{Mean}{\textcolor[gray]{.52}{\textendash{}}} & 72.56 & \mbStatWord{Mean}{\textcolor[gray]{.52}{\textendash{}}} & 36.59 & \mbStatWord{Mean}{\textcolor[gray]{.52}{\textendash{}}} & 54.57 & \mbStatWord{Mean}{\textcolor[gray]{.52}{\textendash{}}} & 78.90 & \mbStatWord{Mean}{\textcolor[gray]{.52}{\textendash{}}} & 62.84 & \mbStatWord{Mean}{\textcolor[gray]{.52}{\textendash{}}} & 70.87 & \mbStatWord{Mean}{\textcolor[gray]{.52}{\textendash{}}} \\
\midrule
100\% & Full OPD & 83.80 & 83.56 & 20.00 & 21.81 & 51.90 & 52.68 & 80.49 & 80.11 & 56.49 & 53.20 & 68.49 & 66.65 & 86.50 & 84.99 & 65.80 & 65.97 & 76.15 & 75.48 \\
\midrule
\mbBudget{Top1} & Random & 74.40 & 73.54 & 10.00 & 8.96 & \mbSecondScore{42.20} & \mbSecondScore{41.25} & 76.83 & 74.05 & 40.28 & 38.16 & \mbThirdScore{58.56} & 56.11 & 81.40 & 80.79 & 64.54 & 64.05 & \mbSecondScore{72.97} & \mbSecondScore{72.42} \\
 & TIP & 70.80 & 72.52 & 8.89 & 9.31 & 39.84 & \mbThirdScore{40.92} & 78.05 & 75.42 & 40.57 & 38.76 & \mbSecondScore{59.31} & \mbThirdScore{57.09} & 83.20 & 82.19 & 55.22 & 59.02 & 69.21 & 70.60 \\
 & TA-OPD & 70.40 & 72.67 & 10.00 & 9.10 & 40.20 & 40.89 & 76.83 & 76.87 & 39.72 & 37.86 & 58.27 & \mbSecondScore{57.36} & 81.00 & 80.70 & 58.55 & 60.31 & 69.77 & 70.50 \\
 & IER & 73.00 & 73.08 & 8.89 & 7.85 & 40.94 & 40.46 & 73.17 & 72.83 & 36.78 & 36.79 & 54.97 & 54.81 & 82.40 & 81.99 & 58.70 & 62.05 & \mbThirdScore{70.55} & \mbThirdScore{72.02} \\
 & DIAL-OPD & 74.60 & 73.06 & 8.89 & 8.61 & \mbThirdScore{41.74} & 40.84 & 72.56 & 73.09 & 36.68 & 36.70 & 54.62 & 54.90 & 58.50 & 56.44 & 28.42 & 34.68 & 43.46 & 45.56 \\
\rowcolor[gray]{0.965}
\cellcolor{white} & \textbf{NormProxy} & 79.40 & 77.24 & 16.67 & 13.61 & \mbFirstScore{48.03} & \mbFirstScore{45.42} & 81.10 & 78.54 & 37.54 & 37.27 & \mbFirstScore{59.32} & \mbFirstScore{57.91} & 84.20 & 82.78 & 63.80 & 62.18 & \mbFirstScore{74.00} & \mbFirstScore{72.48} \\
\midrule
\mbBudget{0.1\%} & Random & 81.00 & 78.76 & 16.67 & 15.76 & \mbThirdScore{48.83} & \mbThirdScore{47.26} & 79.27 & 78.12 & 45.02 & 41.92 & 62.15 & 60.02 & 81.00 & 80.41 & 61.21 & 63.54 & 71.11 & 71.97 \\
 & TIP & 81.80 & 79.41 & 17.78 & 16.46 & \mbSecondScore{49.79} & \mbSecondScore{47.94} & 78.66 & 77.32 & 48.91 & 44.66 & 63.78 & \mbThirdScore{60.99} & 74.20 & 81.58 & 63.80 & 62.81 & 69.00 & 72.19 \\
 & TA-OPD & 70.00 & 71.67 & 12.22 & 9.79 & 41.11 & 40.73 & 78.66 & 76.94 & 51.56 & 44.50 & \mbThirdScore{65.11} & 60.72 & 83.40 & 82.87 & 64.84 & 63.71 & \mbThirdScore{74.12} & \mbThirdScore{73.29} \\
 & IER & 73.00 & 73.08 & 7.78 & 7.92 & 40.39 & 40.50 & 78.66 & 77.29 & 47.30 & 41.13 & 62.98 & 59.21 & 83.70 & 83.26 & 66.17 & 64.05 & \mbSecondScore{74.94} & \mbSecondScore{73.65} \\
 & DIAL-OPD & 69.60 & 68.19 & 7.78 & 7.99 & 38.69 & 38.09 & 81.71 & 79.34 & 54.22 & 48.68 & \mbSecondScore{67.96} & \mbSecondScore{64.01} & 79.10 & 79.72 & 62.32 & 61.89 & 70.71 & 70.81 \\
\rowcolor[gray]{0.965}
\cellcolor{white} & \textbf{NormProxy} & 83.40 & 81.50 & 18.89 & 19.24 & \mbFirstScore{51.14} & \mbFirstScore{50.37} & 79.88 & 78.09 & 56.78 & 50.30 & \mbFirstScore{68.33} & \mbFirstScore{64.19} & 85.60 & 83.74 & 64.91 & 63.93 & \mbFirstScore{75.26} & \mbFirstScore{73.84} \\
\midrule
\mbBudget{1\%} & Random & 81.80 & 79.53 & 23.33 & 17.78 & \mbSecondScore{52.57} & \mbThirdScore{48.65} & 79.27 & 78.47 & 50.90 & 46.98 & 65.08 & 62.72 & 77.40 & 81.38 & 44.12 & 60.27 & 60.76 & 70.82 \\
 & TIP & 86.60 & 82.46 & 16.67 & 19.86 & \mbThirdScore{51.63} & \mbSecondScore{51.16} & 78.05 & 78.39 & 52.32 & 47.59 & 65.19 & 62.99 & 85.50 & 84.07 & 65.58 & 64.33 & 75.54 & 74.20 \\
 & TA-OPD & 80.20 & 77.03 & 18.89 & 16.94 & 49.54 & 46.98 & 79.88 & 77.67 & 55.92 & 49.40 & \mbThirdScore{67.90} & 63.53 & 85.40 & 83.74 & 66.03 & 65.38 & 75.71 & \mbThirdScore{74.56} \\
 & IER & 77.00 & 76.55 & 10.00 & 11.18 & 43.50 & 43.87 & 80.49 & 78.35 & 55.55 & 49.48 & \mbFirstScore{68.02} & \mbThirdScore{63.92} & 86.40 & 85.11 & 65.66 & 65.08 & \mbSecondScore{76.03} & \mbFirstScore{75.09} \\
 & DIAL-OPD & 80.20 & 76.86 & 18.89 & 15.00 & 49.54 & 45.93 & 81.10 & 78.93 & 54.60 & 50.24 & 67.85 & \mbSecondScore{64.58} & 84.80 & 83.39 & 66.77 & 65.45 & \mbThirdScore{75.78} & 74.42 \\
\rowcolor[gray]{0.965}
\cellcolor{white} & \textbf{NormProxy} & 85.60 & 82.75 & 22.22 & 19.93 & \mbFirstScore{53.91} & \mbFirstScore{51.34} & 80.49 & 78.51 & 55.36 & 52.47 & \mbSecondScore{67.92} & \mbFirstScore{65.49} & 86.20 & 84.78 & 66.32 & 65.18 & \mbFirstScore{76.26} & \mbSecondScore{74.98} \\
\midrule
\mbBudget{5\%} & Random & 85.60 & 83.02 & 22.22 & 20.42 & 53.91 & \mbThirdScore{51.72} & 79.88 & 78.43 & 51.85 & 49.90 & 65.86 & 64.16 & 83.40 & 82.50 & 62.25 & 63.59 & 72.83 & 73.04 \\
 & TIP & 84.40 & 83.69 & 22.22 & 20.83 & 53.31 & \mbSecondScore{52.26} & 79.27 & 78.85 & 54.50 & 51.88 & 66.89 & 65.37 & 86.10 & 84.91 & 67.36 & 65.92 & \mbThirdScore{76.73} & \mbSecondScore{75.42} \\
 & TA-OPD & 86.00 & 82.10 & 23.33 & 20.28 & \mbSecondScore{54.67} & 51.19 & 79.27 & 79.54 & 56.49 & 53.18 & 67.88 & \mbFirstScore{66.36} & 85.20 & 84.56 & 67.36 & 65.82 & 76.28 & 75.19 \\
 & IER & 87.60 & 83.21 & 21.11 & 19.72 & \mbThirdScore{54.36} & 51.47 & 81.71 & 79.76 & 56.59 & 52.89 & \mbFirstScore{69.15} & \mbSecondScore{66.33} & 86.80 & 85.05 & 66.84 & 65.79 & \mbSecondScore{76.82} & \mbFirstScore{75.42} \\
 & DIAL-OPD & 84.00 & 80.44 & 18.89 & 17.99 & 51.44 & 49.21 & 81.71 & 79.84 & 55.07 & 51.95 & \mbSecondScore{68.39} & 65.89 & 85.90 & 84.76 & 66.69 & 65.44 & 76.30 & 75.10 \\
\rowcolor[gray]{0.965}
\cellcolor{white} & \textbf{NormProxy} & 86.60 & 83.72 & 24.44 & 21.18 & \mbFirstScore{55.52} & \mbFirstScore{52.45} & 81.10 & 79.57 & 55.64 & 52.52 & \mbThirdScore{68.37} & \mbThirdScore{66.05} & 87.00 & 84.93 & 67.51 & 65.57 & \mbFirstScore{77.25} & \mbThirdScore{75.25} \\
\midrule
\mbBudget{50\%} & Random & 84.80 & 83.49 & 22.22 & 21.25 & \mbThirdScore{53.51} & \mbFirstScore{52.37} & 79.88 & 79.23 & 56.49 & 53.32 & \mbSecondScore{68.19} & 66.28 & 85.80 & 84.41 & 66.69 & 64.37 & 76.25 & 74.39 \\
 & TIP & 85.20 & 83.58 & 20.00 & 19.79 & 52.60 & 51.68 & 80.49 & 79.99 & 56.21 & 52.84 & \mbFirstScore{68.35} & \mbSecondScore{66.42} & 86.80 & 85.02 & 67.21 & 65.83 & \mbSecondScore{77.00} & \mbFirstScore{75.43} \\
 & TA-OPD & 86.00 & 83.56 & 23.33 & 19.58 & \mbSecondScore{54.67} & 51.57 & 78.05 & 79.54 & 55.07 & 53.05 & 66.56 & 66.29 & 85.50 & 84.34 & 65.51 & 65.51 & 75.50 & 74.92 \\
 & IER & 84.80 & 83.35 & 22.22 & 21.18 & \mbThirdScore{53.51} & \mbSecondScore{52.27} & 79.27 & 79.92 & 55.07 & 52.81 & 67.17 & \mbThirdScore{66.36} & 85.80 & 84.89 & 66.47 & 65.62 & 76.13 & 75.26 \\
 & DIAL-OPD & 84.80 & 83.74 & 21.11 & 20.49 & 52.96 & \mbThirdScore{52.11} & 80.49 & 79.88 & 55.55 & 52.65 & \mbThirdScore{68.02} & 66.27 & 87.10 & 85.06 & 66.54 & 65.58 & \mbThirdScore{76.82} & \mbThirdScore{75.32} \\
\rowcolor[gray]{0.965}
\cellcolor{white} & \textbf{NormProxy} & 85.00 & 84.00 & 24.44 & 20.07 & \mbFirstScore{54.72} & 52.03 & 78.66 & 79.88 & 56.68 & 53.19 & 67.67 & \mbFirstScore{66.54} & 86.60 & 85.09 & 68.47 & 65.67 & \mbFirstScore{77.53} & \mbSecondScore{75.38} \\
\bottomrule
\end{tabular*}
\endgroup
\caption{Performance at matched token budgets (\%). \emph{Final} shows the last score of each run, with the teacher and initial student as references. \emph{Mean} averages all evaluations, including step 0. \emph{Macro} averages the two benchmarks per task. Purple marks the top three distinct scores in each Macro column at each budget, darkest first.}
\label{tab:matched-budget-selectors}
\end{table*}

\begingroup
\hypersetup{citecolor=red,linkcolor=red}
\subsection{From Logit Gradients to Token Scores}
\label{sec:identification}

To efficiently identify tokens with large parameter gradients, we use the gradient at the start of backpropagation. Let $z_t$ denote the student's temperature-scaled logits and $J_t=\partial z_t/\partial\theta$ their Jacobian. By the chain rule, $g_t=J_t^\top\nabla_{z_t}\ell_t$. At the sampling policy, Equation~\ref{eq:gradient} gives
\[
 \nabla_{z_t}\ell_t=-\frac{A_t}{N}\bigl(e_{y_t}-p_S(\cdot\mid s_t)\bigr),
\]
where $e_{y_t}$ is the one-hot vector for $y_t$. Given $N$, we need only the teacher and student probabilities of $y_t$ to compute the gradient's $\ell_1$ norm \citep[Eqs.~12--13]{shao2026sampled}.
\[
 \norm{\nabla_{z_t}\ell_t}_1=\frac{2}{N}|A_t|\bigl(1-p_S(t)\bigr).
\]
Removing the length factor $1/N$ and the constant $2$ gives the \textbf{NormProxy} score
\begin{equation}
 q_t=\frac{N}{2}\norm{\nabla_{z_t}\ell_t}_1=|A_t|\bigl(1-p_S(t)\bigr).
 \label{eq:proxy}
\end{equation}
The score multiplies the absolute teacher--student log-probability gap by the probability the student assigns to alternatives. Both factors are available from the OPD forward passes, so selection requires no additional backpropagation.

We select the highest-scoring tokens and retain the signed advantage $A_t$ in the loss. We next evaluate how well NormProxy recovers high-norm tokens and how much of the net projection the selected tokens retain.
\par
\endgroup

\begin{figure}[t]
  \centering
  \includegraphics[width=\columnwidth]{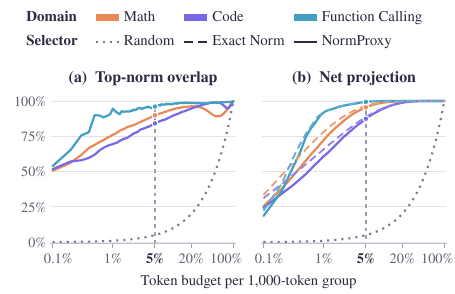}
  \caption{\textbf{NormProxy reliably identifies high-norm tokens.} (a) Top-norm overlap. (b) Net projection of the selected tokens. Exact Norm ranks tokens by parameter gradient norm. Random shows the expectation under uniform sampling. We average both metrics over complete groups at initialization. Dots mark the 5\% budget.}
  \label{fig:normproxy-calibration}
\end{figure}

\begingroup
\hypersetup{citecolor=red,linkcolor=red}
\subsection{Recovering High-Norm Tokens}

Using the same 500 responses per task as in Section~\ref{sec:setup}, we form consecutive groups of 1,000 valid tokens while preserving each token's original context. Within each group, we select the top $k$ tokens and compute the full group gradient $G$ (Equation~\ref{eq:gradient}).

\paragraph{Top-norm overlap.}
We measure the fraction of NormProxy's top $k$ tokens that also rank among the top $k$ by parameter gradient norm. At a 5\% budget, NormProxy recovers 84.1--96.1\% of the highest-norm tokens across tasks, compared with 5\% in expectation for uniform sampling (Figure~\ref{fig:normproxy-calibration}a).

\paragraph{Net projection.}
We use Equation~\ref{eq:net-projection} to measure the net projection of the selected tokens onto $G$. With just 5\% of tokens, NormProxy retains 87.4--99.4\% of the net projection, within 1.3 percentage points of Exact Norm in all three tasks (Figure~\ref{fig:normproxy-calibration}b).

In the middle and final stages of training, NormProxy still recovers most high-norm tokens and retains a net projection close to that of Exact Norm (Appendix~\ref{app:stages}).
\par
\endgroup

\begingroup
\hypersetup{citecolor=red,linkcolor=red}
\section{Experiments}
\label{sec:experiments}

Section~\ref{sec:sparse-opd} shows that NormProxy reliably identifies tokens with large gradient norms. How well can the student learn from supervision on these tokens alone?

We first compare token selection methods at matched supervision budgets (\S\ref{sec:main-results}). We then examine the role of each factor in NormProxy (\S\ref{sec:normproxy-ablation}) and investigate why different selection rules can be effective (\S\ref{sec:selectors}). Appendix~\ref{app:protocol} describes the training and evaluation protocols.

\subsection{Performance at Matched Budgets}
\label{sec:main-results}
We compare NormProxy with uniform random sampling (Random) and four existing methods (TIP, \mbox{TA-OPD}, IER, and \mbox{DIAL-OPD}). For each task and budget, we vary only the token selection rule (Appendix~\ref{app:selection}).

Whether we supervise just one token per batch (Top1) or 0.1\% of the valid tokens, NormProxy ranks first in mean Macro on Math, Code, and Function Calling (Table~\ref{tab:matched-budget-selectors}). At 1\%, NormProxy's final Macro scores are comparable to those of full OPD on all three tasks, although its mean scores over training remain slightly lower.

The relative performance of the other methods varies by task. At 0.1\%, \mbox{DIAL-OPD} ranks second in mean Macro on Code but trails Random on both Math and Function Calling. At Top1, all four existing methods trail Random on these two tasks.

In our experiments with AdamW, performance gaps generally narrow as the supervision budget increases. At 5\%, several methods approach the performance of full OPD, and the leading method varies by task. At 50\%, the mean Macro score of every method, including Random, is within about one point of the full OPD score on each task.

\begin{figure*}[!t]
  \centering
  \includegraphics[width=\textwidth]{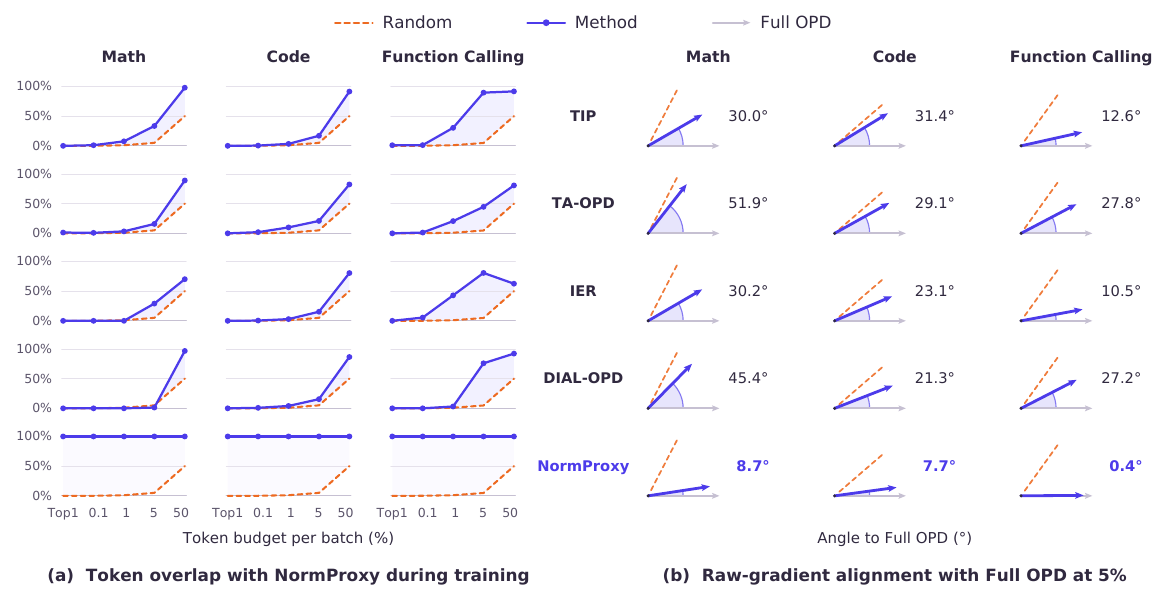}
  \hypersetup{citecolor=red,linkcolor=red}
  \caption{\textbf{Existing methods generally overlap more with NormProxy and align better with full OPD than Random does.}
  \textbf{(a)} Token overlap across budgets, pooled over training steps.
  \textbf{(b)} Gradient angles at initialization. Arrows show the mean of the per-batch angles to the full OPD gradient.}
  \label{fig:matched-budget-overlap}
\end{figure*}

\subsection{Ablation of NormProxy}
\label{sec:normproxy-ablation}
To examine the contribution of each factor, we rank tokens by $|A_t|$, $1-p_S(t)$, or their product (NormProxy). The $|A_t|$ rule ranks positive and negative advantages together by magnitude. \citet{liu2026extreme} rank tokens by signed advantage within each response and select those with the highest or lowest values.

We first evaluate the three rules using the metrics in \S\ref{sec:sparse-opd}.2. Across training stages and budgets, NormProxy generally achieves higher top-norm overlap and greater net projection than either factor alone (Appendix~\ref{app:ablation-ranks}, Figure~\ref{fig:ablation-budgets}).

\begingroup
\begin{table}[t]
\centering
\begingroup
\small
\setlength{\tabcolsep}{1pt}
\renewcommand{\arraystretch}{1.12}
\begin{tabular*}{\columnwidth}{@{\extracolsep{\fill}}lcccc@{}}
\toprule
\textbf{Task} & \textbf{Metric} & $|A|$ & $1-p$ & \textbf{NormProxy} \\
\midrule
\raisebox{-0.56\normalbaselineskip}[0pt][0pt]{Math}
 & Final & 48.38 & 50.19 & \textbf{51.14} \\
 & Mean  & 48.67 & 49.25 & \textbf{50.37} \\
\cmidrule{2-5}
\raisebox{-0.56\normalbaselineskip}[0pt][0pt]{Code}
 & Final & 66.82 & 64.02 & \textbf{68.33} \\
 & Mean  & 62.89 & 61.72 & \textbf{64.19} \\
\cmidrule{2-5}
\raisebox{-0.56\normalbaselineskip}[0pt][0pt]{Function Calling}
 & Final & 75.18 & 72.75 & \textbf{75.26} \\
 & Mean  & 73.49 & 72.88 & \textbf{73.84} \\
\bottomrule
\end{tabular*}
\endgroup
\caption{NormProxy ablation at a 0.1\% token budget.}
\label{tab:normproxy-component-ablation}
\end{table}

\endgroup

During training, each rule ranks all valid tokens in a batch and selects the top 0.1\%. In the runs reported in Table~\ref{tab:normproxy-component-ablation}, NormProxy achieves higher mean and final Macro scores than either factor alone on all three tasks.
\par
\endgroup

\begingroup
\hypersetup{citecolor=red,linkcolor=red}
\subsection{Why Do Different Selection Rules Work?}
\label{sec:selectors}
At a 5\% budget, several methods approach the performance of full OPD despite using different scoring criteria (\S\ref{sec:main-results}). Do their training gains share a common source?

\paragraph{Overlap with NormProxy.}
We apply NormProxy to each method's own training batches at the same budget. We measure overlap as the fraction of the method's selected tokens that NormProxy also selects (Figure~\ref{fig:matched-budget-overlap}a). Across the four existing methods, three tasks, and five budgets, overlap with NormProxy exceeds that of Random in 44 of 60 comparisons. In 32 of the 34 cases where a method outperforms Random in mean Macro, it also has higher overlap with NormProxy (Table~\ref{tab:matched-budget-selectors}).

\begin{figure*}[t]
  \centering
  \includegraphics[width=\textwidth]{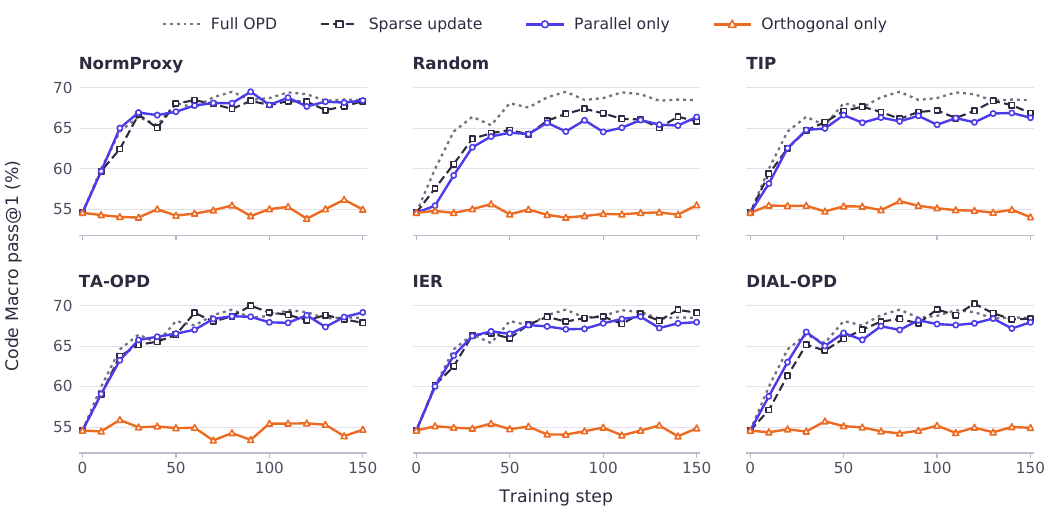}
  \hypersetup{citecolor=red,linkcolor=red}
  \caption{\textbf{The parallel component alone preserves most of the training gains.} We decompose each sparse AdamW update relative to the full OPD update on Code at a 5\% token budget.}
  \label{fig:code5-update-curves}
\end{figure*}

As the budget increases from 0.1\% to 1\% on Function Calling, overlap with NormProxy grows more for each of the four methods than for Random. We see the same pattern on Code as the budget increases from 1\% to 5\%. At the higher budget for each task, all four methods outperform Random by at least one point in mean Macro. On Math, two methods that trail Random at 1\% nearly catch up at 5\% as their overlap with NormProxy increases.

We next ask whether this shared preference also translates into closer alignment with the full gradient. At initialization, we apply all methods to the same batches of responses, with each method selecting 5\% of the valid tokens per batch. For each batch, we measure the angle between the sum of the selected tokens' gradients and the full OPD gradient. After aggregating across batches, we find that all four methods yield smaller angles than Random on all three tasks (Figure~\ref{fig:matched-budget-overlap}b). The same pattern holds midway through and at the end of full OPD training (Appendix~\ref{app:stages}, Figure~\ref{fig:stage-alignment}).

\paragraph{AdamW Update Decomposition.}
\label{sec:update-components}
Given this alignment with the full gradient, can we preserve each method's performance by retaining only the component of its AdamW update parallel to the full OPD update?

At each step, we compute a sparse AdamW update using only the selected tokens and a full AdamW update using all valid tokens. Both computations start from the same model parameters, batch, and optimizer state. We decompose the sparse update into components parallel and orthogonal to the full update. For each method, we train two additional students, one using only the parallel component and the other using only the orthogonal component. We preserve each component's original magnitude and apply the same weight decay in both runs (Appendix~\ref{app:components}).

We evaluate all six methods on Math (1\%), Code (5\%), and Function Calling (0.1\%). Across these 18 comparisons, using only the parallel component never lowers mean Macro by more than 0.80 points relative to the original sparse update (see Figure~\ref{fig:code5-update-curves} for Code). In all 12 comparisons on Math and Function Calling, the parallel component alone matches or exceeds the original mean Macro score (Appendix~\ref{app:components}, Figures~\ref{fig:math1-update-curves} and~\ref{fig:fc01-update-curves}).

With the orthogonal component alone, mean Macro scores on Code remain close to their initial values for all six methods. In 11 of the 12 runs on Math and Function Calling, the mean Macro score falls below the score at initialization.

These results suggest that the gains from different selection rules arise primarily from the component of the sparse update parallel to the full OPD update. On each of the three tasks, every existing method that achieved higher average performance than Random retained its lead when both used only the parallel component.
\par
\endgroup

\begingroup
\hypersetup{citecolor=red,linkcolor=red}
\section{What Sets Key Tokens Apart?}
\label{sec:functions}
A few high-norm tokens carry most of the learning signal. What do they have in common? For each of the 500 responses per task in Figure~\ref{fig:concentration}, we call the top 5\% of tokens by raw gradient norm \emph{key tokens}. We examine their positions, roles, and the student's uncertainty when predicting them.

\subsection{Positional Distribution}
\label{sec:gradient-position}
\textbf{Key tokens tend to occur early.}
We split each response into thirds by valid token count. At initialization, the first third contains the largest share of key tokens in each task (Table~\ref{tab:top-gradient-position}), averaging 37.9\% in Math, 42.2\% in Code, and 54.5\% in Function Calling. This pattern largely persists in the middle and later stages of training (Appendix~\ref{app:stages}).

\begin{table}[!ht]
\centering
\small
\setlength{\tabcolsep}{4pt}
\begin{tabular*}{\columnwidth}{@{\extracolsep{\fill}}lccc@{}}
\toprule
\textbf{Task} & \textbf{Early} & \textbf{Middle} & \textbf{Late} \\
\midrule
Math             & 37.9 & 31.6 & 30.5 \\
Code             & 42.2 & 32.5 & 25.3 \\
Function Calling & 54.5 & 22.9 & 22.6 \\
\bottomrule
\end{tabular*}
\caption{Mean share of key tokens by position (\%).}
\label{tab:top-gradient-position}
\end{table}

\begin{figure*}[!t]
\centering
\begin{minipage}[t]{\columnwidth}
\centering
\footnotesize
\setlength{\tabcolsep}{1pt}
\renewcommand{\arraystretch}{1.00}
\newcommand{\rolebar}[1]{\rowcolor[gray]{0.95}[0pt][0pt]\multicolumn{4}{@{}c@{}}{\textbf{#1}}\\}
\newcommand{\subrole}[1]{\hspace*{4pt}#1}
\newcommand{\scorehead}[1]{{\fontsize{7.5}{8}\selectfont\textbf{#1}}}
\begin{tabular*}{\columnwidth}{@{\extracolsep{\fill}}lr@{\hspace{9.3pt}}r@{\hspace{9.3pt}}r@{\hspace{9.75pt}}}
\toprule
\textbf{Functional role} & \multicolumn{3}{@{}r@{}}{\scorehead{All}\hspace{5.25pt}\scorehead{Top\,5\%}\hspace{5.25pt}\scorehead{Btm.\,5\%}\hspace*{1.5pt}}\\
\midrule
\rolebar{Math}
\addlinespace[1.75pt]
\textbf{Setup and planning} & \textbf{31.9} & \textbf{41.9} & \textbf{27.5} \\
\subrole{Problem restatement} & 10.0 & 10.8 & 9.8 \\
\subrole{Modeling and assumptions} & 7.7 & 8.6 & 7.6 \\
\subrole{Strategy selection and revision} & 14.2 & 22.5 & 10.2 \\
\addlinespace[3.45pt]
\textbf{Execution and reporting} & \textbf{68.1} & \textbf{57.8} & \textbf{72.5}\\
\subrole{Derivation and computation} & 64.0 & 52.9 & 68.9 \\
\subrole{Answer and summary} & 4.0 & 4.8 & 3.6 \\
\addlinespace[2.05pt]
\rolebar{Code}
\addlinespace[1.75pt]
\textbf{Setup and planning} & \textbf{51.5} & \textbf{67.2} & \textbf{23.5} \\
\subrole{Problem restatement} & 10.2 & 10.9 & 5.5 \\
\subrole{Problem modeling} & 8.4 & 9.2 & 5.3 \\
\subrole{Algorithm design and code planning} & 32.9 & 47.1 & 12.7 \\
\addlinespace[2.65pt]
\textbf{Execution and reporting} & \textbf{48.4} & \textbf{32.6} & \textbf{76.5}\\[3pt]
\subrole{Python implementation} & 33.2 & 14.9 & 67.7 \\[3pt]
\subrole{Explanation and summary} & 15.2 & 17.7 & 8.8 \\
\addlinespace[3pt]
\rolebar{Function Calling}
\addlinespace[1.75pt]
\textbf{Structural delimiters} & \textbf{21.7} & \textbf{62.4} & \textbf{5.5}\\
\addlinespace[3.5pt]
\textbf{Call content} & \textbf{76.3} & \textbf{37.3} & \textbf{94.5}\\
\addlinespace[1.75pt]
\bottomrule
\end{tabular*}
\captionof{table}{Role shares (\%) among all tokens and the top and bottom 5\% by gradient norm. We pool counts across responses, including EOS and unlisted tokens.}
\label{tab:functional-role-proportions}

\end{minipage}\hfill%
\begin{minipage}[t]{\columnwidth}

\centering
\begingroup
\small
\definecolor{caseink}{HTML}{382692}
\definecolor{casefill}{HTML}{E5E1FF}
\definecolor{caselow}{HTML}{983907}
\definecolor{caselowbg}{HTML}{FFE4CE}
\newcommand{\tokenmark}[3]{{\setlength{\fboxsep}{1.15pt}\colorbox{#1}{\rule[-1.6pt]{0pt}{8.4pt}\textcolor{#2}{\bfseries #3}}}}
\newcommand{\casehigh}[1]{\tokenmark{casefill}{caseink}{#1}}
\newcommand{\casebottom}[1]{\tokenmark{caselowbg}{caselow}{#1}}
\newcommand{\casehead}[1]{\rowcolor[gray]{0.95}[0pt][0pt]\multicolumn{1}{@{}c@{}}{\textbf{#1}}\\}
\newcommand{\casepart}[1]{{\itshape\color{casegray}#1}\par\vspace{0.9pt}}
\definecolor{casegray}{HTML}{454952}
\footnotesize
\renewcommand{\arraystretch}{1.00}
\begin{tabular}{@{}p{\columnwidth}@{}}
\toprule
\textbf{Response excerpt}\hfill\smash{\casehigh{Top 5\%}}\quad\smash{\casebottom{Btm.\ 5\%}}\\
\midrule
\casehead{Math}
\begin{minipage}[c][44.15pt][c]{\linewidth}
\raggedright
\casepart{Strategy selection and revision}\vspace{0.9pt}
{\small Try a quadratic \casehigh{polynomial}: $f(x)=ax^2+bx+c$.\\[2pt]
Let's \casehigh{try} $f(x)=ax^2$, since that's a \casehigh{natural} candidate.\par}
\end{minipage}\\
\begin{minipage}[c][33.10pt][c]{\linewidth}
\raggedright
\casepart{Derivation and computation}\vspace{0.9pt}
{\small $f\text{\casebottom{$(x+f(y))$}}=a(x+f(y))^2=a(x+ay^2)^2$\par}
\end{minipage}\\
\casehead{Code}
\begin{minipage}[c][36.0pt][c]{\linewidth}
\raggedright
\casepart{Algorithm design and code planning}
{\small Add the \casehigh{partial} sum from the last partial cycle.\par}
\vspace{1pt}
{\ttfamily\# \casehigh{Number} of \casehigh{full} cycles and remaining terms\par}
\end{minipage}\\
\begin{minipage}[c][47.4pt][c]{\linewidth}
\raggedright
\casepart{Python implementation}
{\ttfamily
remaining\_terms = N - pre\_cycle\_length\\[1pt]
num\_cycles = remaining\_terms \casebottom{//} cycle\_length\\[1pt]
remaining\_terms = remaining\_terms \casebottom{\%} cycle\_length\par}
\end{minipage}\\
\casehead{Function Calling}
\begin{minipage}[c][27.0pt][c]{\linewidth}
\raggedright\ttfamily
\casehigh{[}\kern-1pt\relax\{\textquotedbl{}name\textquotedbl{}: \textquotedbl{}find\_duplicate\_number\textquotedbl{}, \textquotedbl{}arguments\textquotedbl{}: \{\textquotedbl{}nums\textquotedbl{}: [1, 2, \kern-1pt\relax\casebottom{3}\kern-1pt\relax, 3, 4, \kern-1pt\relax\casebottom{5}\kern-1pt\relax\casehigh{]\}}\kern-1pt\relax\}, \textrm{\ldots}]\par
\end{minipage}\\
\bottomrule
\end{tabular}
\endgroup
\caption{\textbf{Key tokens can mark decision points.} We highlight examples of high-norm tokens in purple and low-norm tokens in orange.}
\label{fig:key-token-cases}
\end{minipage}
\end{figure*}

\subsection{Functional Roles}
What roles do key tokens play in a response?

\paragraph{Role Annotation.}
We assign roles using a language model and task-specific rules, independently of gradient norms (see Appendix~\ref{app:functional-labels}).

\paragraph{Role Distribution.}
Key tokens are more likely to express strategy choices or revisions in Math, describe algorithm design and planning in Code, or serve as structural delimiters in Function Calling (Table~\ref{tab:functional-role-proportions}). Among key tokens, these roles account for 1.59, 1.43, and 2.87 times their overall shares, respectively. Among the bottom 5\% by gradient norm, each share is below its overall level. This pattern persists in mid-to-late training (Appendix~\ref{app:stages}). Our findings on strategy choice and revision align with evidence that OPD-induced changes in feature activity can cluster at decision tokens signaling reflection or a shift in strategy \citep{yu2026crosscoders}.

Figure~\ref{fig:key-token-cases} illustrates these roles. In Function Calling, even a delimiter can signal a decision, such as whether to make another call.

\subsection{Student Uncertainty}
Semantic annotations highlight decision points, while high predictive entropy provides a quantitative signal of where reasoning may branch \citep{wang2025highentropy,xiao2026dear,evans2026eden}. We compare the student's full-vocabulary entropy across positions with different gradient norms.

\textbf{The student is less certain at key positions.}
At initialization, mean entropy at these positions is \mbox{3.5--8.4} times the task mean, compared with nearly zero for the bottom 5\% by gradient norm (Table~\ref{tab:student-entropy-by-gradient}). The same pattern holds midway through and at the end of training (Appendix~\ref{app:stages}).

\begin{table}[!ht]
\centering
\small
\setlength{\tabcolsep}{4pt}
\begin{tabular*}{\columnwidth}{@{\extracolsep{\fill}}lccc@{}}
\toprule
\textbf{Task} & \textbf{All tokens} & \textbf{Top 5\%} & \textbf{Btm.\ 5\%} \\
\midrule
Math             & 0.148 & \textbf{0.895} & $2.21 \times 10^{-5}$ \\
Code             & 0.295 & \textbf{1.039} & $9.85 \times 10^{-8}$ \\
Function Calling & 0.095 & \textbf{0.800} & $1.27 \times 10^{-4}$ \\
\bottomrule
\end{tabular*}
\caption{Mean student entropy (nats) at temperature 0.7 for Math and 1.0 for Code and Function Calling.}
\label{tab:student-entropy-by-gradient}
\end{table}
\par
\endgroup

\begingroup
\section{Conclusion}
\label{sec:conclusion}

Full OPD supervises every token, yet most of the learning signal comes from a small fraction of tokens with large gradient norms.
These tokens often mark decisions that shape the course and structure of a response.
Our method, NormProxy, identifies them efficiently.
When NormProxy selects just 1\% of tokens per batch for supervision, students rival full OPD's final performance on all three tasks.
Despite their different criteria, existing selection methods often show above-chance overlap with NormProxy and tend to preserve the direction of the full OPD gradient.
Decomposing each method's AdamW updates suggests that its training gains come primarily from the component parallel to the full OPD update.
\par
\endgroup

\section*{Limitations}

Although most of the learning signal comes from a small fraction of tokens in all three tasks, we examine only one teacher--student pair per task. Future work could investigate how this concentration varies with the initial performance gap between teacher and student.

Our analysis of token-level gradients offers a unified perspective on how students learn under OPD and on the common mechanism underlying different token selection methods. Although sparse supervision uses only a small fraction of tokens, our current implementation requires the student to finish generating all responses in a batch before we can select those tokens. A smaller supervision budget therefore does not necessarily shorten end-to-end training time.

\bibliography{references/references}

\appendix
\clearpage
\section{Experimental Protocol}
\label{app:protocol}

\subsection{Models and Training Data}
\paragraph{Math.}
Qwen3-1.7B generates responses and \href{https://huggingface.co/Qwen/Qwen3-4B-Instruct-2507}{Qwen3-4B-Instruct-2507} scores them \citep{qwen2025qwen3}. Math33333 denotes the 33,333 math prompts in the \href{https://huggingface.co/datasets/bhheo/nvidia_open_reasoning_balanced_100k}{balanced release} of OpenMathReasoning \citep{moshkov2025openmath}. We use the questions only.

\paragraph{Code.}
The student is Qwen3-4B \citep{qwen2025qwen3}. The teacher is the \href{https://huggingface.co/Keven16/Qwen3-4B-Non-Thinking-RL-Code-Step1200}{non-thinking code RL checkpoint at step 1,200} from \citet{yang2026gopd}. We use the \href{https://huggingface.co/datasets/Keven16/G-OPD-Training-Data/tree/main/Eurus}{G-OPD release} of Eurus-RL-Code \citep{cui2025prime}, which contains 25,276 training prompts.

\paragraph{Function Calling.}
The student is \href{https://huggingface.co/Qwen/Qwen2.5-Coder-1.5B-Instruct}{Qwen2.5-Coder-1.5B-Instruct} \citep{hui2024coder} and the teacher is Hammer2.1-1.5B \citep{madeagents2024hammer}.
We use \href{https://huggingface.co/datasets/Salesforce/xlam-function-calling-60k}{xLAM-function-calling-60k} \citep{liu2024apigen} with the \href{https://github.com/Thinking-Space/One-Shot-OPD/tree/6b6b1782cc3f04749dd077de19353f839f6bc048/data/prep}{preprocessing code} of \citet{fu2026oneshot}.

\begingroup
\hypersetup{citecolor=red,linkcolor=red}
\subsection{Training and Token Selection}
\label{app:selection}
\definecolor{trainingred}{RGB}{0,0,0}
\begingroup
\hypersetup{citecolor=trainingred,linkcolor=trainingred}
\paragraph{Training setup.}
We disable thinking for both Qwen3 students and sample one response per prompt without top-$k$ or top-$p$ filtering. For each batch of 64 prompts, we clip the gradient norm at 1.0 and update all student parameters once with AdamW \citep{loshchilov2019decoupled}. We use $(\beta_1,\beta_2)=(0.9,0.999)$, $\epsilon=10^{-8}$, and weight decay 0.01. Table~\ref{tab:opd-training-settings} lists settings by task.
\par

\setlength{\intextsep}{4pt plus 1pt minus 1pt}
\begin{table}[!ht]
\centering
\hypersetup{linkcolor=trainingred}
\captionsetup{skip=3pt}
\footnotesize
\setlength{\aboverulesep}{1.5pt}
\setlength{\belowrulesep}{1.5pt}
\setlength{\tabcolsep}{2pt}
\renewcommand{\arraystretch}{0.96}
\begin{tabular*}{\columnwidth}{@{\extracolsep{\fill}}lccc@{}}
\toprule
\textbf{Setting} & \textbf{Math} & \textbf{Code} & \textbf{FC} \\
\midrule
Peak learning rate & $5\times10^{-6}$ & $10^{-6}$ & $10^{-6}$ \\
LR schedule & Cosine & Constant & Constant \\
Warmup steps & 15 & 0 & 0 \\
Rollout temperature & 0.7 & 1.0 & 1.0 \\
Max. prompt tokens & 1,024 & 2,048 & 4,096 \\
Max. response tokens & 8,192 & 4,096 & 2,048 \\
Training steps & 150 & 150 & 300 \\
\bottomrule
\end{tabular*}
\caption{Training settings for the comparisons in Table~\ref{tab:matched-budget-selectors}. On Math, the learning rate decays to $5\times10^{-7}$.}
\label{tab:opd-training-settings}
\end{table}

Full OPD uses all $N$ valid response tokens per batch. We match the budget and loss normalization across sparse methods (Table~\ref{tab:matched-budget-selectors}).
\par
\endgroup

\paragraph{Selection budget.}
At budget $b$, we keep the top $K=\lfloor bN\rfloor$ tokens per batch ($K=1$ for Top1). Random samples $K$ tokens uniformly without replacement. We round down instead of up for \mbox{TA-OPD}, drop IER's one-token minimum per response, and switch \mbox{DIAL-OPD} from per-response to per-batch quotas.

\paragraph{Loss normalization.}
We retain each selected token's signed advantage and its weight $1/N$ from full OPD. For TIP, \mbox{TA-OPD} and \mbox{DIAL-OPD}, this replaces $1/K$ so that reducing the budget does not increase the weight of each selected token.

\paragraph{Ranking scores.}
TIP \citep{xu2026tip} combines student entropy and reverse KL divergence with a soft OR. We cap full-vocabulary entropy at the batch 98th percentile and min--max normalize both inputs.

\mbox{TA-OPD} \citep[Eqs.~9--12, 17 and Sec.~4.3]{wang2026teachability} multiplies forward KL divergence by the teacher's probability mass on the intersection of the teacher's and student's top-16 sets. We compute the divergence after renormalizing both distributions on the union. We scale and clip each factor at its batch 5th and 95th percentiles before multiplying.

IER \citep[Appendix~C.1]{sheng2026ier} scores the reliability of the gradient estimate from a single sampled token. We add that token to the top-16 union.

For DIAL-OPD \citep[Eqs.~5, 8]{zhao2026dial}, we set $\beta=1$ and rank by $|p_T(t)-p_S(t)|$. At $\beta=0$, the ranking would match the $|A_t|$ ablation in \S\ref{sec:normproxy-ablation}.
\par
\endgroup

\ifdim\dimexpr\pagegoal-\pagetotal\relax<5\baselineskip\newpage\fi
\subsection{Checkpoint Evaluation}
\label{app:eval}
\begingroup
\hypersetup{citecolor=red,linkcolor=red}
We use greedy decoding at steps 0, 10, $\ldots$, 150 for Math and Code and 0, 20, $\ldots$, 300 for Function Calling. Macro averages the two benchmarks (Table~\ref{tab:checkpoint-eval}). Final uses the last checkpoint. Mean weights all checkpoints equally, including step~0. We evaluate each teacher separately and use the step-0 scores from full OPD as the student baselines (Table~\ref{tab:matched-budget-selectors}).
\par
\endgroup

\begingroup
\setlength{\intextsep}{6pt plus 1pt minus 1pt}
\begin{table}[!ht]
\centering
\captionsetup{skip=5pt}
\footnotesize
\setlength{\aboverulesep}{1.5pt}
\setlength{\belowrulesep}{1.5pt}
\newcommand{\benchpair}[2]{\begin{tabular}[c]{@{}c@{}}#1\\#2\end{tabular}}
\begin{tabular*}{\columnwidth}{@{\hspace{7pt}\extracolsep{\fill}}ccc@{\hspace{7pt}}}
\toprule
\textbf{Task} & \textbf{Benchmark} & \textbf{Metric} \\
\midrule
Math & \benchpair{\href{https://huggingface.co/datasets/HuggingFaceH4/MATH-500}{MATH500} (500)}{AIME \& HMMT (90)} & Accuracy \\
\midrule
Code & \benchpair{HumanEval+ (164)}{\href{https://github.com/LiveCodeBench/LiveCodeBench}{LiveCodeBench v6} (1,055)} & Pass@1 \\
\midrule
FC & \benchpair{\href{https://huggingface.co/datasets/gorilla-llm/Berkeley-Function-Calling-Leaderboard/tree/61fc0608cfd831fcfbbaa676ebdfef0ed963eeda}{BFCL v3} Non-Live (1,000)}{BFCL v3 Live (1,351)} & AST accuracy \\
\bottomrule
\end{tabular*}
\caption{Benchmarks and metrics by task.}
\label{tab:checkpoint-eval}
\end{table}
\endgroup

Math pairs MATH500 \citep{hendrycks2021math,lightman2024verify} with a pool of 30 problems each from \href{https://huggingface.co/datasets/HuggingFaceH4/aime_2024}{AIME 2024}, \href{https://huggingface.co/datasets/yentinglin/aime_2025}{AIME 2025}, and \href{https://huggingface.co/datasets/MathArena/hmmt_feb_2025}{February 2025 HMMT} \citep{dekoninck2026matharena}. Code uses HumanEval+ \citep{chen2021humaneval,liu2023evalplus} and all of LCB v6 \citep{jain2025livecodebench}. Each BFCL v3 split \citep{patil2025bfcl} pools Simple, Multiple, Parallel and \mbox{Parallel Multiple}.

\twocolumn[{%
\begin{minipage}{\textwidth}
  \captionsetup{type=figure}
  \centering
  \includegraphics[width=.97\textwidth]{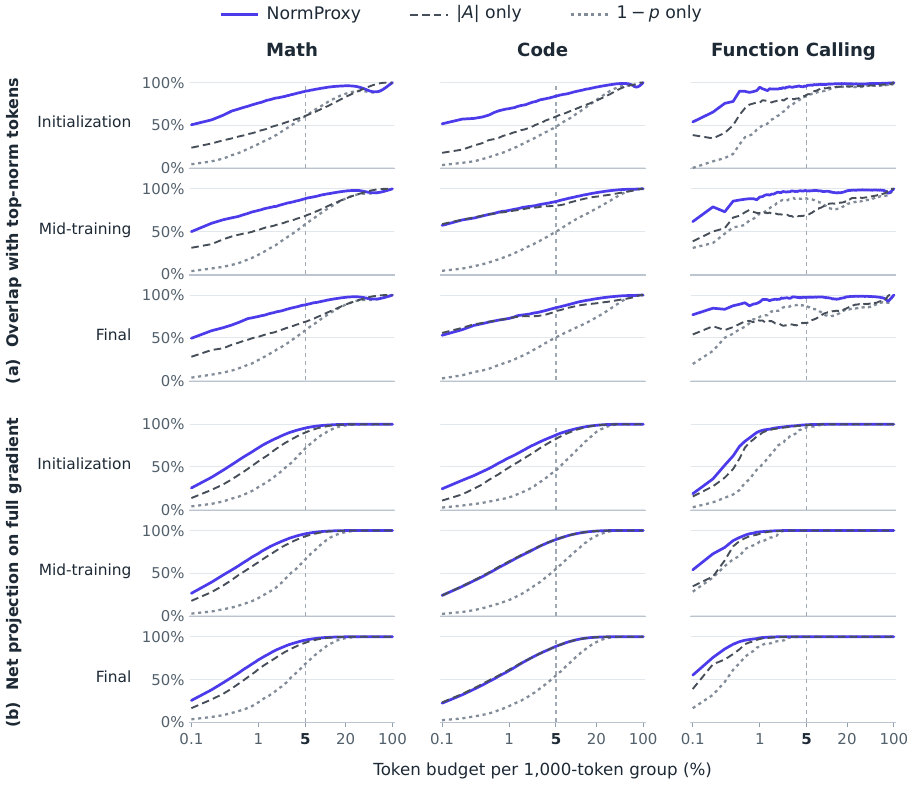}
  \hypersetup{citecolor=red,linkcolor=red}
  \caption{\textbf{Across tasks and training stages, NormProxy generally outperforms either factor alone at budgets of 0.1\% to 5\%.} Panels show (a) top-$k$ overlap and (b) net projection onto the full group gradient, averaged over complete groups of 1,000 valid tokens. Vertical lines mark $k=50$. Figure~\ref{fig:stage-bins} gives the checkpoint steps.}
  \label{fig:ablation-budgets}
\end{minipage}
\par\vspace*{13pt}
}]

\section{Additional Quantitative Results}
\label{app:additional}
\subsection{NormProxy Ablations Across Budgets}
\label{app:ablation-ranks}
\begingroup
\hypersetup{citecolor=red,linkcolor=red}
Figure~\ref{fig:ablation-budgets} extends the ablation in \S\ref{sec:normproxy-ablation} across budgets and training stages.

In Math, NormProxy leads on both metrics at all three checkpoints for budgets from 0.1\% to 5\%.

In Code at 5\%, NormProxy recovers more of the 50 highest-norm tokens per group than $|A_t|$ alone at mid-training (85.1\% vs.\ 80.3\%) and at the final checkpoint (85.2\% vs.\ 81.2\%).

Both methods yield mean net projections that round to 89.41\% at mid-training. At the final checkpoint, the mean is 88.73\% for NormProxy and 88.77\% for $|A_t|$ alone.

In Function Calling at 5\%, NormProxy retains high overlap while all three rules approach 100\% net projection.
\par
\endgroup

\newpage
\subsection{AdamW Update Decomposition}
\label{app:components}
\begingroup
\hypersetup{citecolor=red,linkcolor=red}
Prior work projects gradients onto a subspace learned early in OPD \citep{shen2026geometry}. At each step, we use the full AdamW update on the student's own rollouts as the reference direction.
\par
\endgroup

\begin{figure*}[p]
\centering
\includegraphics[width=\textwidth]{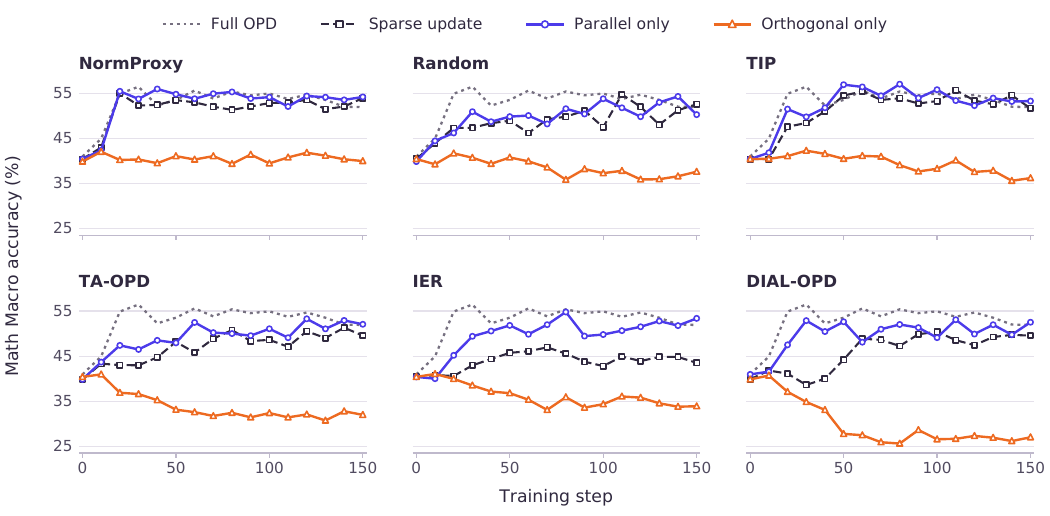}
\caption{\textbf{On Math at 1\%, parallel-only updates raise mean Macro over sparse updates for all six methods.}}
\label{fig:math1-update-curves}
\end{figure*}

\begingroup
For the selected-token update $u_s$ and the full update $u_f\ne 0$ before weight decay, we define
\[
u_{\parallel}=\frac{\langle u_s,u_f\rangle}{\|u_f\|^2}u_f,\qquad
u_{\perp}=u_s-u_{\parallel}.
\]
Each intervention applies one component with the same weight decay.
\par
\endgroup
We compute $u_f$ on the same batch with a copy of the pre-step moments. Only the selected gradient updates the stored moments.
Figures~\ref{fig:math1-update-curves} and~\ref{fig:fc01-update-curves} extend Figure~\ref{fig:code5-update-curves} to Math and FC (see Appendix~\ref{app:eval} for evaluation).

\begin{figure*}[p]
\centering
\includegraphics[width=\textwidth]{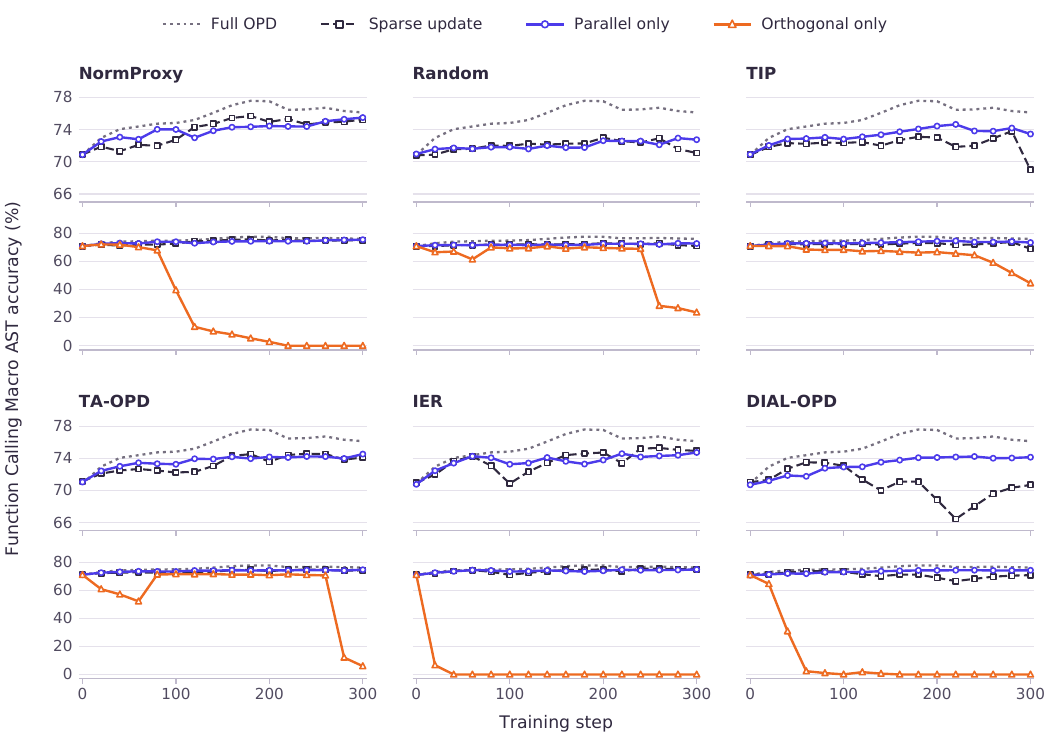}
\caption{\textbf{On Function Calling at 0.1\%, parallel-only updates match or exceed sparse updates in mean Macro for all six methods.} Upper panels magnify the full, sparse and parallel-only updates. Lower panels include the orthogonal-only curve.}
\label{fig:fc01-update-curves}
\end{figure*}

\twocolumn[%
\section{Functional Annotation}
\label{app:functional-labels}

\begin{minipage}{\textwidth}
\captionsetup{type=table}
\centering
\small
\setlength{\tabcolsep}{4.2pt}
\newcommand{\roleblock}[1]{\begin{tabular}[c]{@{}l@{}}#1\end{tabular}}
\begin{tabular}{>{\rule[-9.5pt]{0pt}{23.5pt}}clll}
\toprule
\multicolumn{1}{c}{\rule[-4.5pt]{0pt}{14pt}\textbf{Task}} & \multicolumn{1}{c}{\textbf{Functional role}} & \multicolumn{1}{c}{\textbf{Definition}} & \multicolumn{1}{c}{\textbf{Example}} \\
\midrule
 & Problem restatement & Restate the task or a given constraint. & \roleblock{Find all functions $f$\\that satisfy the given equation.} \\
\rowcolor[gray]{0.95}\cellcolor{white}%
 & Modeling and assumptions & \roleblock{Introduce a variable,\\representation, or assumption.} & Let $c=f(1)$. \\
\textbf{Math} & Strategy selection and revision & Choose or revise a strategy. & Try the special case $f(x)=ax^2$. \\
\rowcolor[gray]{0.95}\cellcolor{white}%
 & Derivation and computation & \roleblock{Calculate, derive,\\check or correct a result.} & \roleblock{For $f(x)=ax^2$, substitution gives\\$f(x+f(y))=a(x+ay^2)^2$.} \\
 & Answer and summary & \roleblock{State the final answer or\\summarize the reasoning.} & The solution is $f(x)=x^2$. \\
\midrule
 & Problem restatement & \roleblock{Restate a requirement,\\interface, or constraint.} & \roleblock{Compute the sum of\\the first $N$ terms.} \\
\rowcolor[gray]{0.95}\cellcolor{white}%
 & Problem modeling & Specify a state or representation. & \roleblock{A dictionary maps each value\\to its first position.} \\
\textbf{Code} & \roleblock{Algorithm design\\and code planning} & \roleblock{Select an algorithm or plan the\\next steps in prose or comments.} & \roleblock{Detect a cycle, then count\\full cycles and the remaining terms.} \\
\rowcolor[gray]{0.95}\cellcolor{white}%
 & Python implementation & Implement a step in Python. & \texttt{cycles = terms // length} \\
 & Explanation and summary & \roleblock{Explain the code, walk through an example,\\or assess correctness and complexity.} & \roleblock{The code skips full cycles, so it\\need not generate all $N$ terms.} \\
\midrule
 & Structural delimiters & \roleblock{Brackets, braces, commas,\\and other call delimiters.} & \roleblock{\texttt{[} opens the list. The token \texttt{]\}} closes\\the array and the argument object.} \\
\rowcolor[gray]{0.95}\cellcolor{white}%
\raisebox{11.75pt}[0pt][0pt]{\textbf{FC}} & Call content & \roleblock{Tool names, argument names\\and values, and field syntax.} & \roleblock{In \texttt{"nums": [1, 2, 3]}, the key,\\colon and numbers are content.} \\
\bottomrule
\end{tabular}
\hypersetup{linkcolor=red}
\caption{Functional roles and examples for Table~\ref{tab:functional-role-proportions}. In Math and Code, the first three roles form \emph{Setup and planning} and the last two form \emph{Execution and reporting}.}
\label{tab:functional-role-definitions}
\end{minipage}

\par\vspace*{16pt}
]

\begingroup
\hypersetup{linkcolor=red}
\paragraph{Passage labels.}
We split Math and Code prose at sentence, list and paragraph boundaries, preserving displayed equations. The 8-bit Code teacher (Appendix~\ref{app:protocol}) sees the role definitions and up to five numbered passages in context, without gradient information. It assigns each passage its main role. Headings and transitions follow the surrounding passage. We retry ambiguous or missing labels individually.

\paragraph{From labels to counts.}
We map roles (Table~\ref{tab:functional-role-definitions}) by character offset and join gradient norms by token position. Math and Code tokens spanning passages generally take the role covering the most non-whitespace characters. Ties favor the first role.

\par
\endgroup
For example, pooling the Math responses in Table~\ref{tab:functional-role-proportions} gives 107,182 tokens for strategy selection and revision out of 756,824 (14.2\%). Among key tokens, the corresponding count is 8,456 out of 37,602 (22.5\%).

\newpage
\begingroup
\hypersetup{linkcolor=red}
\paragraph{Math.}
We review verification clauses individually. Checking or correcting arithmetic counts as computation, introducing assumptions as modeling, and switching methods as strategy revision. In Figure~\ref{fig:key-token-cases}, proposing $f(x)=ax^2$ selects a strategy, while substitution is computation.

\paragraph{Code.}
Python's tokenizer and syntax tree identify implementation code. The model labels prose, comments and docstrings. We refine design and step descriptions using headings and position. A comment anticipating an operation counts as planning, while one explaining a completed statement or example counts as explanation.

\paragraph{Function Calling.}
Any token containing a structural bracket, brace, parenthesis or comma in the parsed call is a delimiter, including \texttt{]\}}. Tool names, argument keys and values, and field syntax such as colons are call content.
\par
\endgroup

\twocolumn[{%
\section{Gradient Concentration over Training}
\label{app:stages}

\begin{minipage}{\textwidth}
\captionsetup{type=figure}
\centering
\includegraphics[width=.94\textwidth]{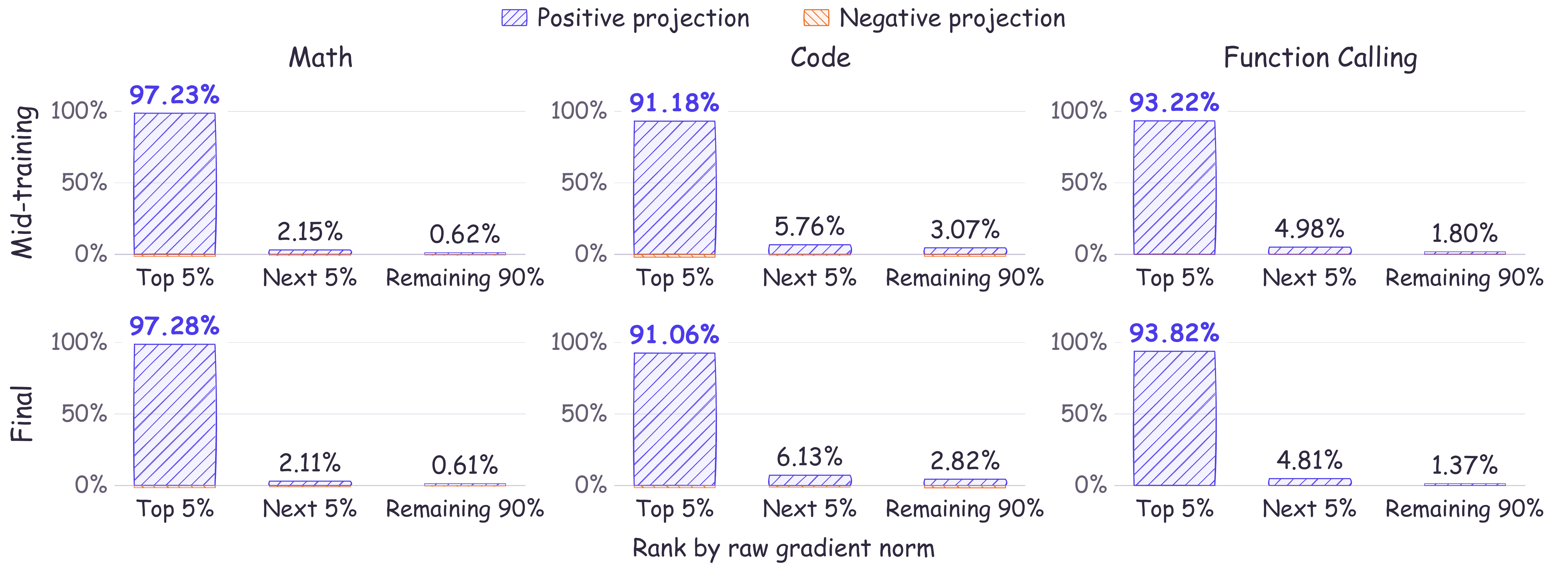}
\hypersetup{linkcolor=red}
\caption{\textbf{The top 5\% by gradient norm retain over 90\% of net projection at both later checkpoints.} Rows show mid-training and final steps for Math (80, 150), Code (75, 150) and Function Calling (160, 300). Bars separate positive and negative contributions as in Figure~\ref{fig:concentration}. Labels average net projection over 500 responses per task and checkpoint.}
\label{fig:stage-bins}
\end{minipage}
\par\vspace{16pt}
\begin{minipage}{\textwidth}
\captionsetup{type=figure}
\centering
\includegraphics[width=\textwidth]{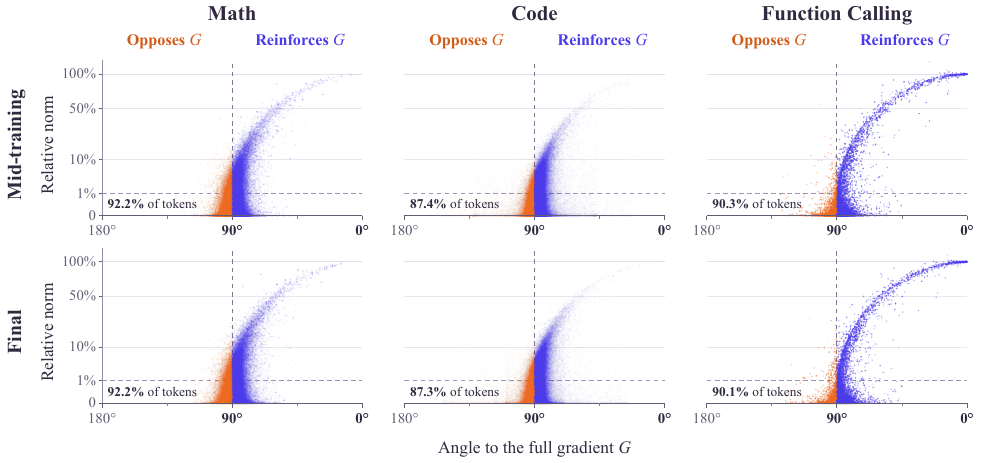}
\hypersetup{linkcolor=red}
\caption{\textbf{At both later checkpoints, most token gradients remain small and larger ones align better with $G$.} As in Figure~\ref{fig:token-gradient-angle}, labels give the share of tokens below the 1\% line. For each task and checkpoint, we average this share over the same 500 responses as in Figure~\ref{fig:stage-bins}.}
\label{fig:stage-token-gradient-angle}
\end{minipage}
\par\vspace*{8pt}
}]

For each task, we hold the teacher and decoding settings fixed across the checkpoints in Figure~\ref{fig:stage-bins}.

\paragraph{Gradient concentration.}
At the two later checkpoints, the bottom 90\% of tokens by gradient norm contribute 0.61--3.07\% of net projection across tasks. In Code, the top 5\% contribute 90.05--91.18\% throughout training even as the median full gradient norm falls from 21.48 to 0.80 (Figures~\ref{fig:concentration} and~\ref{fig:stage-bins}).

\newpage
\paragraph{Gradient norms and directions.}
In Figure~\ref{fig:stage-token-gradient-angle}, $\theta_t$ is the angle between the token gradient $g_t$ and the full response gradient $G$. In Code, the mean fraction of angles between $85^\circ$ and $95^\circ$ rises from 49.5\% at initialization to 87.9\% at mid-training and 88.3\% at the final checkpoint. Across the six later task--checkpoint pairs, the fraction of acute angles ($\theta_t<90^\circ$) remains 29.4--36.4 percentage points higher for the top 5\% of tokens by gradient norm than for the rest.

\twocolumn[{%
\vspace*{10pt}
\begin{minipage}{\textwidth}
\captionsetup{type=figure}
\centering
\includegraphics[width=\textwidth]{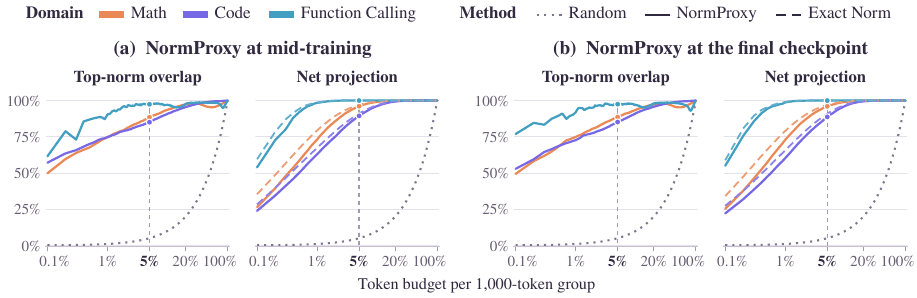}
\hypersetup{linkcolor=red}
\caption{\textbf{At a 5\% budget, NormProxy averages over 85\% top-norm overlap and over 88\% net projection in every task at both checkpoints.} Panels show (a) mid-training and (b) the final checkpoint. Dots mark the 5\% budget as in Figure~\ref{fig:normproxy-calibration}.}
\label{fig:stage-calibration}
\end{minipage}
\par\vspace{36pt}
\begin{minipage}{\textwidth}
\captionsetup{type=figure}
\centering
\includegraphics[width=\textwidth]{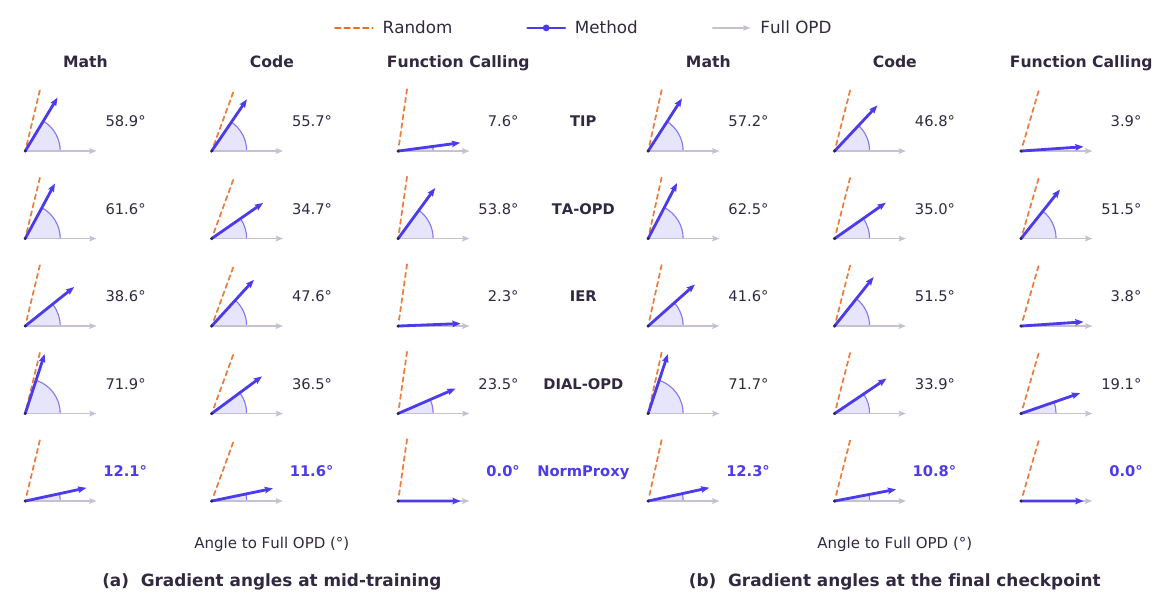}
\hypersetup{linkcolor=red}
\caption{\textbf{All five methods yield smaller mean angles to the full OPD gradient than Random does.} As in Figure~\ref{fig:matched-budget-overlap}b, arrows show gradient directions at a 5\% budget per batch. For Function Calling, NormProxy's angles at \textbf{(a)} mid-training and \textbf{(b)} the final checkpoint both round to $0.0^\circ$.}
\label{fig:stage-alignment}
\end{minipage}
\par\vspace*{19pt}
}]

\paragraph{NormProxy calibration.}
For Figure~\ref{fig:stage-calibration}, we project onto the full gradient of each group of 1,000 consecutive valid tokens and give complete groups equal weight (\S\ref{sec:sparse-opd}.2).

\newpage
\paragraph{Batch gradients.}
For Figure~\ref{fig:stage-alignment}, we compute the angle between the selected-token gradient and the full OPD gradient for each batch, then take the unweighted mean over all batches, including the final partial batch.

\twocolumn[{%
\noindent\begin{minipage}[c]{\columnwidth}
\noindent\textbf{Position.}\enspace%
In Function Calling, the last third contains the most key tokens at mid-training, and the first third leads again at the final checkpoint (Table~\ref{tab:stage-positions}). Most responses contain only one or two key tokens, with a median response length of 48 tokens at both checkpoints.
\end{minipage}\hfill%
\begin{minipage}[c]{\columnwidth}
\captionsetup{type=table}
\centering
\footnotesize
\setlength{\tabcolsep}{1.45pt}
\begin{tabular*}{\columnwidth}{@{\extracolsep{\fill}}lcccccc@{}}
\toprule
 & \multicolumn{3}{c}{\textbf{Mid-training}} & \multicolumn{3}{c}{\textbf{Final}} \\
\cmidrule(lr){2-4}\cmidrule(l){5-7}
\textbf{Task} & \textbf{Early} & \textbf{Middle} & \textbf{Late} & \textbf{Early} & \textbf{Middle} & \textbf{Late} \\
\midrule
Math & 39.5 & 30.7 & 29.8 & 39.0 & 31.3 & 29.7 \\
Code & 42.7 & 31.2 & 26.1 & 44.1 & 31.4 & 24.5 \\
FC & 34.0 & 30.2 & 35.8 & 38.3 & 28.3 & 33.4 \\
\bottomrule
\end{tabular*}
\hypersetup{linkcolor=red}
\caption{Key tokens by response third (\%), averaged over 500 responses per task and checkpoint (Table~\ref{tab:top-gradient-position}).}
\label{tab:stage-positions}
\end{minipage}
\par\vspace{24pt}
\begin{minipage}{\textwidth}
\captionsetup{type=table}
\renewcommand{\arraystretch}{1.12}
\centering
\small
\setlength{\tabcolsep}{3pt}
\begin{tabular*}{\textwidth}{@{\extracolsep{\fill}}lrrr@{\hspace{17pt}}rrr@{\hspace{1.3pt}}}
\toprule
 & \multicolumn{3}{c}{\textbf{Mid-training}} & \multicolumn{3}{c}{\textbf{Final}} \\
\cmidrule(lr){2-4}\cmidrule(l){5-7}
\textbf{Functional role} & \textbf{All} & \textbf{Top 5\%} & \textbf{Btm.\ 5\%} & \textbf{All} & \textbf{Top 5\%} & \textbf{Btm.\ 5\%} \\
\midrule
\rowcolor[gray]{0.95}[0pt][0pt]\multicolumn{7}{@{}c@{}}{\textbf{Math}} \\
\addlinespace[1.5pt]
\textbf{Setup and planning} & \textbf{30.7} & \textbf{39.8} & \textbf{25.3} & \textbf{31.1} & \textbf{39.8} & \textbf{26.0} \\
\hspace*{7pt}{Problem restatement} & 10.3 & 11.2 & 9.6 & 10.5 & 10.8 & 10.0 \\
\hspace*{7pt}{Modeling and assumptions} & 7.6 & 8.9 & 6.9 & 7.7 & 9.3 & 7.1 \\
\hspace*{7pt}{Strategy selection and revision} & 12.8 & 19.7 & 8.8 & 13.0 & 19.7 & 9.0 \\
\addlinespace[3pt]
\textbf{Execution and reporting} & \textbf{69.2} & \textbf{60.1} & \textbf{74.7} & \textbf{68.8} & \textbf{60.1} & \textbf{74.0} \\
\hspace*{7pt}{Derivation and computation} & 64.2 & 55.6 & 69.2 & 63.1 & 55.4 & 67.9 \\
\hspace*{7pt}{Answer and summary} & 5.1 & 4.5 & 5.5 & 5.7 & 4.8 & 6.1 \\
\addlinespace[3pt]
\rowcolor[gray]{0.95}[0pt][0pt]\multicolumn{7}{@{}c@{}}{\textbf{Code}} \\
\addlinespace[1.5pt]
\textbf{Setup and planning} & \textbf{52.6} & \textbf{65.3} & \textbf{22.7} & \textbf{52.4} & \textbf{65.3} & \textbf{23.4} \\
\hspace*{7pt}{Problem restatement} & 13.7 & 16.9 & 7.4 & 14.1 & 17.2 & 7.7 \\
\hspace*{7pt}{Problem modeling} & 5.0 & 6.2 & 2.4 & 5.0 & 6.3 & 2.4 \\
\hspace*{7pt}{Algorithm design and code planning} & 33.9 & 42.2 & 12.9 & 33.3 & 41.8 & 13.3 \\
\addlinespace[3pt]
\textbf{Execution and reporting} & \textbf{47.4} & \textbf{34.5} & \textbf{77.3} & \textbf{47.5} & \textbf{34.6} & \textbf{76.6} \\
\hspace*{7pt}{Python implementation} & 18.3 & 5.2 & 58.5 & 18.0 & 4.6 & 57.7 \\
\hspace*{7pt}{Explanation and summary} & 29.1 & 29.3 & 18.7 & 29.5 & 30.0 & 18.9 \\
\addlinespace[3pt]
\rowcolor[gray]{0.95}[0pt][0pt]\multicolumn{7}{@{}c@{}}{\textbf{Function Calling}} \\
\addlinespace[1.5pt]
\textbf{Structural delimiters} & \textbf{22.6} & \textbf{43.4} & \textbf{4.2} & \textbf{22.6} & \textbf{45.6} & \textbf{3.5} \\
\textbf{Call content} & \textbf{75.5} & \textbf{55.0} & \textbf{95.8} & \textbf{75.5} & \textbf{53.5} & \textbf{96.5} \\
\bottomrule
\end{tabular*}
\hypersetup{linkcolor=red}
\caption{Role shares (\%) pooled over 500 responses per task and checkpoint. As in Table~\ref{tab:functional-role-proportions}, we rank tokens within responses and count EOS and unlisted tokens in the denominators.}
\label{tab:stage-roles}
\end{minipage}
\par\vspace{24pt}
\begin{minipage}{\textwidth}
\captionsetup{type=table}
\renewcommand{\arraystretch}{1.12}
\centering
\small
\setlength{\tabcolsep}{3pt}
\begin{tabular*}{\textwidth}{@{\extracolsep{\fill}}lccc@{\hspace{18pt}}ccc@{}}
\toprule
 & \multicolumn{3}{c}{\textbf{Mid-training}} & \multicolumn{3}{c}{\textbf{Final}} \\
\cmidrule(lr){2-4}\cmidrule(l){5-7}
\textbf{Task} & \textbf{All tokens} & \textbf{Top 5\%} & \textbf{Btm.\ 5\%} & \textbf{All tokens} & \textbf{Top 5\%} & \textbf{Btm.\ 5\%} \\
\midrule
Math & 0.193 & \textbf{0.973} & $4.58 \times 10^{-5}$ & 0.189 & \textbf{0.967} & $5.04 \times 10^{-5}$ \\
Code & 0.448 & \textbf{1.212} & $3.45 \times 10^{-4}$ & 0.451 & \textbf{1.203} & $5.69 \times 10^{-4}$ \\
Function Calling & 0.030 & \textbf{0.274} & $3.55 \times 10^{-5}$ & 0.028 & \textbf{0.254} & $3.49 \times 10^{-5}$ \\
\bottomrule
\end{tabular*}
\hypersetup{linkcolor=red}
\caption{Mean student entropy (nats) pooled over 500 responses per task and checkpoint using the temperatures and token groups in Table~\ref{tab:student-entropy-by-gradient}.}
\label{tab:stage-entropy}
\end{minipage}
\par\vspace*{15pt}
}]

\paragraph{Functional roles.}
We use the annotation rules in Appendix~\ref{app:functional-labels}. In Function Calling, the share of structural delimiters among key tokens falls from 62.4\% at initialization (Table~\ref{tab:functional-role-proportions}) to 43.4\% at mid-training and 45.6\% at the final checkpoint (Table~\ref{tab:stage-roles}). Their overall share stays near 22\%.

\newpage
\paragraph{Student entropy.}
At both later checkpoints, mean entropy on key tokens is about five times the task mean in Math, three times in Code and nine times in Function Calling (Table~\ref{tab:stage-entropy}).

\end{document}